\pdfoutput=1
\documentclass[10pt,twocolumn,letterpaper]{article}
\usepackage[pagenumbers]{cvpr}
\usepackage[T1]{fontenc}
\usepackage{amsmath,amssymb,graphicx,booktabs,multirow,tabularx,microtype,xspace}
\usepackage{dblfloatfix}

\DeclareMathOperator{\clip}{clip}
\DeclareMathOperator{\sigmoid}{sigmoid}
\DeclareMathOperator{\logit}{logit}

\newcommand{\QOneOriginalSuccess}{70.4}
\newcommand{\QOneChangedSuccess}{65.8}
\newcommand{\QOneOriginalBaseline}{44.2}
\newcommand{\QOneChangedBaseline}{25.4}

\newcommand{\HardwareFineTunedSuccess}{66.25}
\newcommand{\HardwareAimiSuccess}{87.5}

\newcommand{\AblationFeedbackRows}{%
One initial plan & 6/39 & 15.4 & 0 & 40\\
Full feedback & 33/39 & 84.6 & 5 & 120\\
}

\newcommand{\ImageRefreshRows}{%
Current image & 32/40 & 80.0 & 3 & 112\\
Repeated first frame & 9/40 & 22.5 & 4 & 98\\
}

\newcommand{\InspectionPolicyRows}{%
Fixed sweep & 31/40 & 77.5 & 1 & 126\\
Adaptive inspection & 38/40 & 95.0 & 0 & 117\\
}

\newcommand{\PigInspectionPolicyRows}{%
Fixed sweep & 29/40 & 72.5 & 2 & 125\\
Adaptive inspection & 37/40 & 92.5 & 2 & 106\\
}

\definecolor{cvprblue}{rgb}{0.21,0.49,0.74}
\usepackage[pagebackref,breaklinks,colorlinks,allcolors=cvprblue]{hyperref}

\title{REVEAL: Agentic In-Hand Manipulation for Visual Exploration}
\hypersetup{
  pdftitle={REVEAL: Agentic In-Hand Manipulation for Visual Exploration},
  pdfauthor={Jiaju Yin, Ke Zhang, Zhenhui Zhang, Lixin Xu, Heng Zhang, Jie Tan, Xiyue Dong, Menghao Yin, Renjing Xu}
}

\newcommand{\aff}[1]{\textnormal{$^{#1}$}}

\author{
  {\fontsize{10.95}{13}\selectfont\bfseries Jiaju Yin\aff{1,2,*} \quad Ke Zhang\aff{1,2,*} \quad Zhenhui Zhang\aff{2} \quad Lixin Xu\aff{1,2} \quad Heng Zhang\aff{3}} \\[3pt]
  {\fontsize{10.95}{13}\selectfont\bfseries Jie Tan\aff{2} \quad Xiyue Dong\aff{1,2} \quad Menghao Yin\aff{1,2} \quad Renjing Xu\aff{1,\dagger}} \\[6pt]
  {\normalsize $^{1}$HKUST (Guangzhou) \qquad $^{2}$BrainCo \qquad $^{3}$Carnegie Mellon University} \\[4pt]
  {\small $^{*}$Equal contribution \qquad $^{\dagger}$Corresponding author: {\hypersetup{urlcolor=black}\href{mailto:renjingxu@hkust-gz.edu.cn}{\textcolor{black}{\texttt{renjingxu@hkust-gz.edu.cn}}}}} \\[4pt]
  {\small Project page: \url{https://reveal-inhand.github.io/}}
}

\makeatletter
\patchcmd{\@maketitle}{\vskip .5em}{\vskip 0pt}{}{\PackageError{reveal-layout}{Author spacing patch failed}{}}
\patchcmd{\@maketitle}{\vspace*{12pt}}{\vspace*{4pt}}{}{\PackageError{reveal-layout}{Title footer spacing patch failed}{}}
\patchcmd{\@maketitle}{\vspace*{24pt}}{\vspace*{10pt}}{}{\PackageError{reveal-layout}{Title author spacing patch failed}{}}
\patchcmd{\abstract}{\vspace*{12pt}}{\vspace*{4pt}}{}{\PackageError{reveal-layout}{Abstract spacing patch failed}{}}
\makeatother

\begin{document}
\raggedbottom
\AtBeginEnvironment{table}{\renewcommand{\arraystretch}{1.10}}
\twocolumn[{
\maketitle
\vspace{-4pt}
\begingroup
\centering
\includegraphics[width=0.98\textwidth]{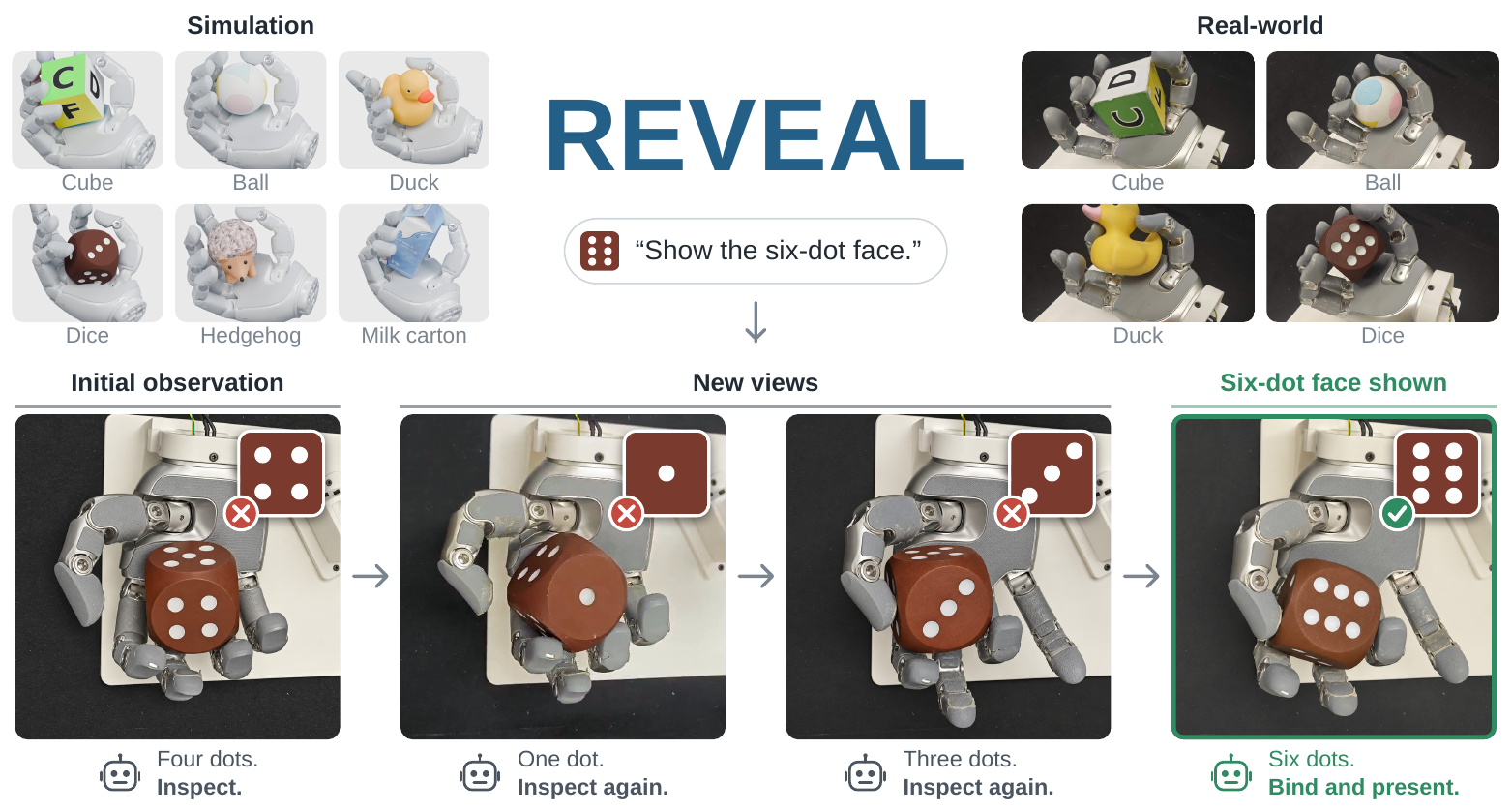}
\par
\captionsetup{skip=4pt}
\captionof{figure}{\textbf{Agentic in-hand manipulation for visual exploration.} A language instruction guides inspection and presentation of the six-dot face. Top: simulated and physical objects. Bottom: real video frames with schematic face and agent-decision annotations.}
\label{fig:teaser}
\par\endgroup
\vspace{8pt}
}]
\begin{abstract}
Dexterous in-hand manipulation is an important skill for robots to reposition and use objects. However, a language-specified target is often hidden from the camera while the object sits in a dexterous hand, so the robot has to look before it can present anything. We introduce REVEAL, an agentic framework in which the agent decides where to turn the object and for how long, reads the mark from whatever view it produces, and picks the orientation the hand should present. Underneath, a local policy built on an occlusion-robust pose estimator keeps the object tracked and held steady through the seconds each decision takes. Because every view is chosen rather than scheduled, the hand keeps finding the mark while it holds the object; giving the same agent repeated chances with the first frame instead of the current one recovers little of that gain. On six simulated objects, REVEAL reaches \QOneOriginalSuccess\% mean success against \QOneOriginalBaseline\% for the strongest baseline, and on four physical objects it completes \HardwareAimiSuccess\% of trials against \HardwareFineTunedSuccess\%. What an agentic system contributes to a dexterous hand is therefore not a better goal but a better view.
\end{abstract}

\begin{figure*}[!t]
\centering
\includegraphics[width=\textwidth]{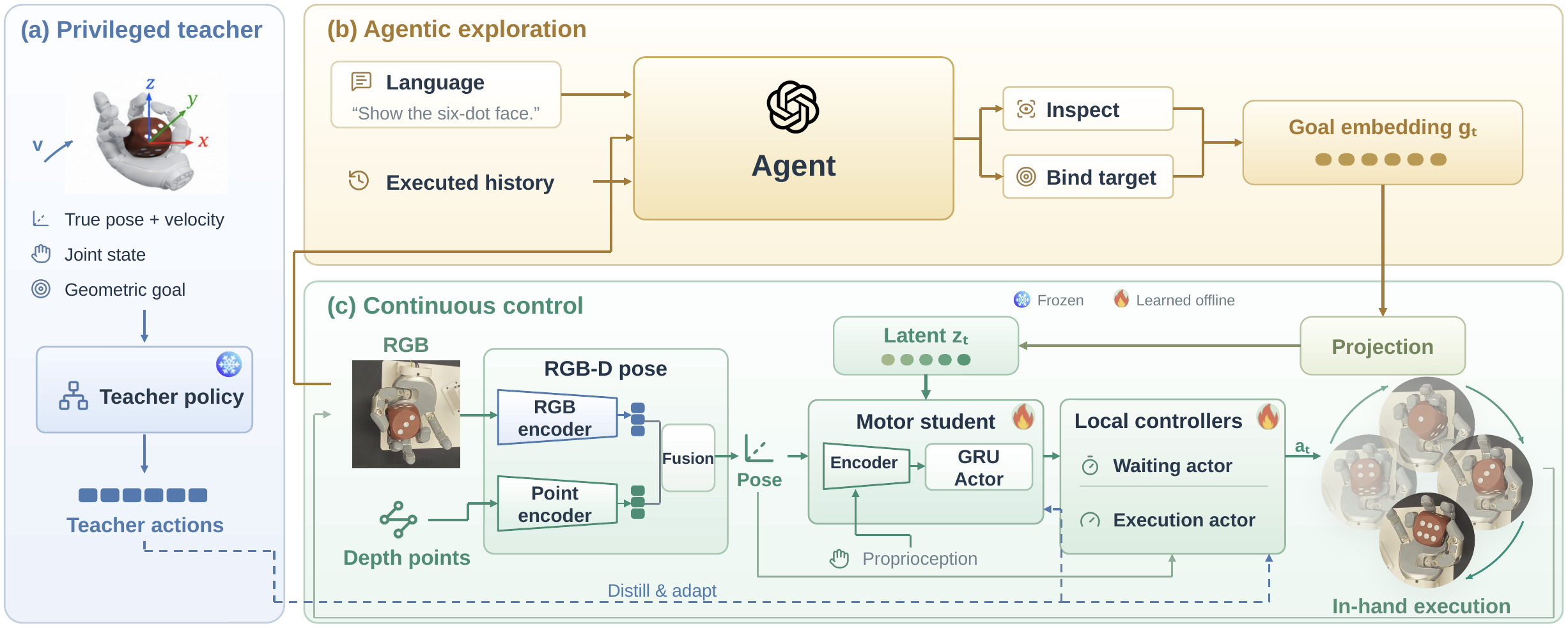}
\caption{\textbf{REVEAL overview.} (a) A frozen teacher supervises training. (b) The agent chooses inspections and binds targets. (c) Its goal embedding is projected into the motor student's latent input; RGB-D pose feedback and local controllers guide execution. Dashed arrows mark training supervision.}
\label{fig:pipeline}
\end{figure*}

\section{Introduction}
A robot hand that holds an object also hides it. Fingers cover part of the surface, and whatever faces the palm or points away from the camera cannot be seen at all. For most learned in-hand controllers, this is a nuisance for state estimation and nothing more, because the goal is given in advance as a target pose or a goal image~\cite{bhardwaj2026viserdex,bhardwaj2026goaldex,kedia2026simtoolreal}. It becomes the central problem once the goal is given in language. Asked to \emph{show the six-dot face}, the robot may be holding the dice with that face against its palm, and nothing in the image it receives says which of the six faces the instruction means (Fig.~\ref{fig:teaser}).

Before it can act, it has to look: roll the dice through its fingers, bring a face into the camera, count the dots, and only then settle on an orientation to present. This is active perception~\cite{bajcsy1988active,bohg2017interactive}, except that the viewpoint is moved by contact-rich finger motion and a poor choice can drop the object. A vision-language model can reason about which face to bring into view next, but it takes seconds to answer (about five in our trials), and during those seconds the object still has to be tracked and held at every control step, under exactly the finger occlusion that inspection produces.

REVEAL treats this as two visual processes at different rates. A slow \emph{semantic} process decides what is on the object: an agent reads the instruction and the current image, chooses the direction and duration of each roll, and, once six dots appear in a view, links that face to a motor goal. We call this \emph{target binding}, and it is what turns a phrase like \emph{six-dot face} into a skill the hand can execute. A fast \emph{geometric} process tracks where the object is: an RGB-D network fuses image features with measured surface points to estimate pose at every control step, and this pose drives a goal-conditioned policy for the Revo3 hand. Two teacher-supervised local controllers bridge the two rates, holding the object stable while a reply is pending and correcting the policy's commands once a goal is bound.

Controlled studies change one ingredient at a time, and each of these parts earns its place: fresh images rather than a repeated first frame account for the benefit of feedback, agent-chosen inspections beat a fixed sweep, and learned slowing with joint correction beats both fixed slowing and uninterrupted execution. As a complete system, REVEAL holds the requested face while it finds it, on six simulated objects under both the original and a deliberately changed target-to-skill mapping, and on four physical objects. Our contributions are:
\begin{itemize}
\item An agentic framework for in-hand visual exploration, in which the agent chooses how to look and binds a visual target to a motor goal from successive observations.\item A perception and control layer that holds the object steady while the agent reasons, combining an occlusion-robust RGB-D pose estimator with teacher-supervised local controllers.
\item Controlled studies isolating fresh observations, inspection choice and waiting control, with six-object, changed-mapping, two-language and four-object real-hand evaluations.
\end{itemize}

\section{Related Work}

\paragraph{Agentic active perception.}
Active perception selects observations to resolve uncertainty~\cite{bajcsy1988active}, while interactive perception uses physical actions to create informative sensory evidence~\cite{bohg2017interactive}. Language-model-based robot agents connect task instructions to skills, programs and spatial constraints~\cite{ichter2023saycan,liang2022codepolicies,huang2023voxposer,huang2025rekep}. Inner Monologue uses textual feedback about the scene and action outcomes to update its plans~\cite{huang2023innermonologue}. We focus on agentic active perception within a grasp: the robot selects in-hand actions to reveal a target that is not directly identifiable from the initial observation. Successive images guide further inspection and establish which motor goal matches the requested target.

\paragraph{In-hand manipulation.}
Reinforcement learning has enabled multi-object reorientation in simulation~\cite{chen2022reorientation} and in-hand control on physical hands~\cite{openai2018dexterity,qi2023hora}. Vision and touch improve feedback during manipulation~\cite{qi2023rotateit,yang2025anyrotate}, while residual learning supports transfer of dexterous behaviors~\cite{li2025maniptrans}. Recent goal-conditioned methods differ in how they specify and reach the desired object configuration. ViserDex combines monocular pose estimation with teacher--student policy learning~\cite{bhardwaj2026viserdex}. GoalDex conditions a visuomotor policy on a goal image without intermediate pose estimation~\cite{bhardwaj2026goaldex}, and SimToolReal trains a shared policy to move diverse tools to supplied goal poses~\cite{kedia2026simtoolreal}. These motor policies provide ways to execute a specified goal. Our task also requires determining that goal from visual evidence collected during manipulation.

\paragraph{Control under inference delay.}
Large models answer more slowly than robots move. Real-time chunking~\cite{black2025rtc}, online action correction~\cite{sendai2025a2c2}, delay-aware preference learning~\cite{zhu2026deflect} and latency-aware RL~\cite{zhu2026arli} keep action-generating policies consistent across inference delays, and LiMA separates sparse intent generation from fast execution~\cite{chen2026lima}. These methods anticipate a future action chunk. In our setting the pending reply is a discrete goal that arrives seconds later, with no chunk to anticipate, so the controller has to hold the object through the wait rather than phase-shift a trajectory.

\section{Method}
\label{sec:method}
REVEAL answers two visual questions at two rates (Fig.~\ref{fig:pipeline}). \emph{What is on the object} is answered every few seconds by an agent that looks at RGB images and decides how to inspect. \emph{Where the object is} is answered at every control step by an RGB-D pose estimator, whose output drives a recurrent motor policy and two local controllers. Training has three stages: a privileged teacher and its distilled student for the Revo3 hand, adaptation of the student to a goal embedding produced by the agent, and learning of the local controllers. Every object goes through the same pipeline and has its own weights. We use the cube as the running example.

\subsection{Problem formulation}
\label{sec:task}
The robot holds an object and receives an instruction $\ell$ that names a surface target, such as a letter printed on one face. Each target has a \emph{presentation pose}: a fixed reference orientation of the object in which that target faces up. We call each of these six reference orientations a \emph{skill}, so that naming a target and naming a skill come to the same thing. The task is to bring the object to the presentation pose of the requested target and stop there, without dropping it. We score the full orientation, including rotation about the face normal, so that the mark is always shown the same way. This is stricter than merely exposing the correct face. Because the target may not be identifiable in the first image, hand motion serves two purposes: it exposes new views, and it later carries the object to the presentation pose.

At step $t$ the agent receives an RGB image $I_t$, the instruction, the history of executed actions and a summary of measured state, and emits a goal embedding $g_t$, a vector that names the skill to execute. The motor policy takes proprioception and history $x_t$, the measured object pose $\hat p_t$ and its recurrent state $h_t$, and proposes joint targets $u_t$. Local controllers turn these proposals into commands $a_t$. We write $m_t=1$ while an agent request is pending. Inspecting and binding are separate decisions: an inspection skill turns the object to obtain a view, and the target is bound only when the agent says so.

\subsection{Goal-Conditioned Motor Skills}
\paragraph{Local motor policy.}
We train a teacher and a student for the Revo3 hand following ViserDex~\cite{bhardwaj2026viserdex}. The teacher uses privileged simulation state and geometric goals. It stays frozen and supplies the action labels for everything that follows. The student keeps its encoders, recurrent core and actor.

\paragraph{Goal-embedding adaptation.}
The original student is told where to go by a target quaternion. An agent cannot supply one before it has seen the target, so we give the student a discrete interface instead. A goal embedding $g_t$ is a 768-dimensional vector drawn from a bank $B=\{g_1,\ldots,g_6\}$ of six, one per skill, each corresponding to a reference object orientation. The vectors are precomputed text embeddings of the skill names~\cite{tschannen2025siglip2}. A learned projection replaces the student's geometric goal inputs:
\begin{align}
 z_t&=\tanh(W_g g_t+b_g),\\
 (u_t,h_{t+1})&=\pi_\theta([x_t,z_t],\hat p_t,h_t).
\label{eq:student}
\end{align}
The adapted student receives neither the target quaternion nor the relative-goal quaternion. The agent selects a skill ID, which retrieves its embedding from $B$ and specifies the motor goal without supplying a target pose.

The embeddings index motor skills rather than the visible marks. Their reference orientations stay fixed when the target-to-skill mapping changes, so the agent must determine the new association from images. This allows the same learned motor skills to serve different target mappings without retraining the motor policy.

We fit the projection and the recurrent policy to the frozen teacher's actions with a DAgger-style procedure~\cite{ross2011dagger}. We first warm up the projection with an action MSE loss. Recurrent adaptation then adds a decoder that reconstructs the normalized privileged state, with the goal quaternion removed, under an MSE loss with weight 0.2. The teacher and the decoder are used only in training.

\subsection{Semantic Vision: Exploration and Target Binding}
\label{sec:exploration}
\begin{figure}[!b]
\centering
\includegraphics[width=\columnwidth]{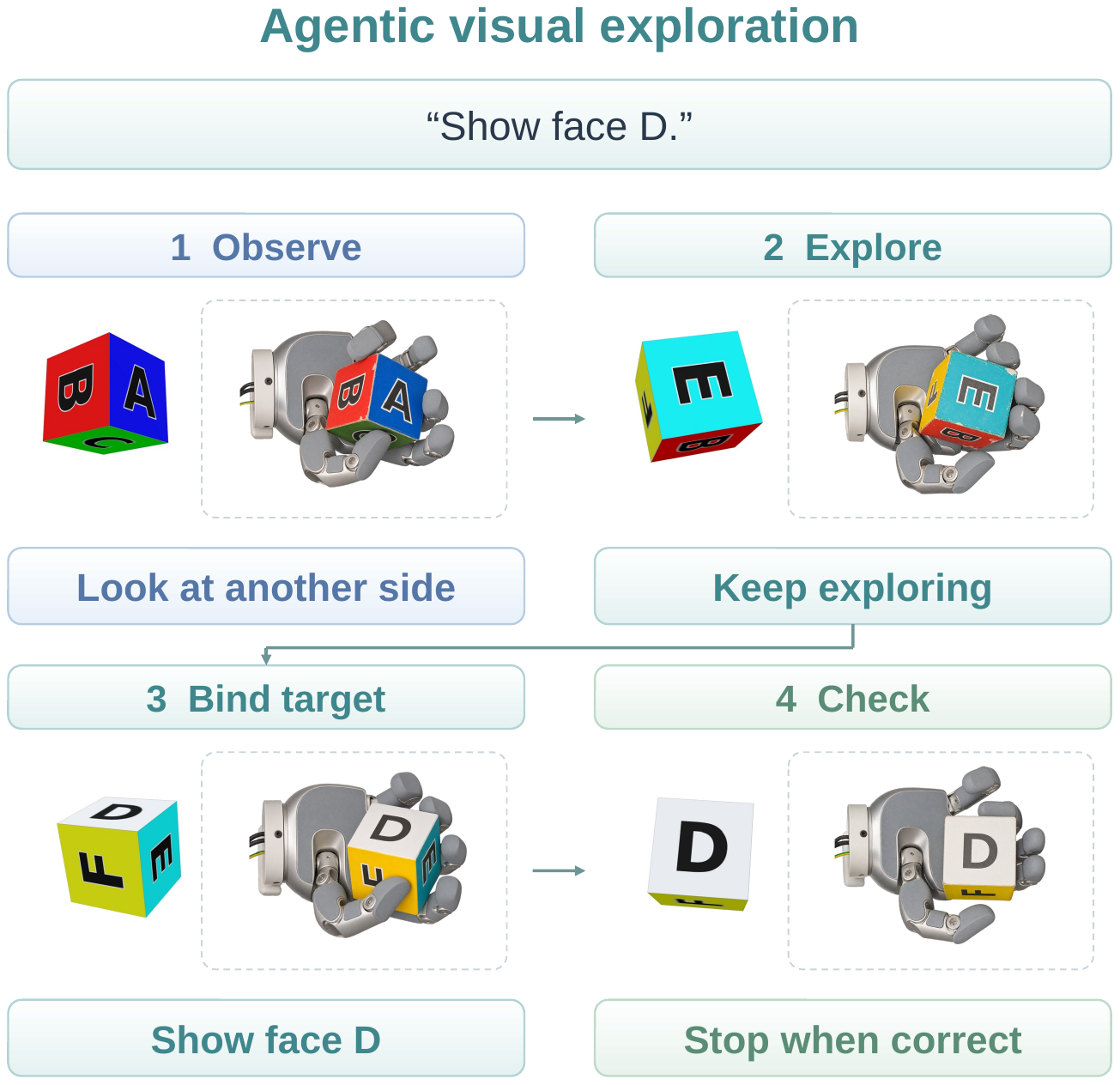}
\caption{\textbf{Agentic visual exploration.} The agent observes, inspects to expose new faces, binds the target once it appears, and stops after presenting it.}
\label{fig:exploration}
\end{figure}

The agent uses the instruction, current RGB image, executed history, measured skill errors and binding/request status. It receives no true pose or correctness labels. Its choices are inspect, reorient, verify, stop and abstain. At call $j$, issued at control step $t_j$, it selects
\begin{equation}
 c_j=\mathcal{A}(\ell,I_{t_j},H_j,\hat{s}_{t_j}),
 \label{eq:agent-decision}
\end{equation}
where $H_j$ is executed history, $\hat{s}_{t_j}$ is measured state, and $c_j$ specifies the action and relevant skill, duration and target declaration.

Inspection selects a motor skill and a duration of 10--90 steps to change the view, without declaring that the target has been found. The resulting image guides the next decision. History records executed actions rather than unexecuted proposals, so decisions reflect what the hand actually did.

Once the mark is identified, the agent associates it with a skill. This \emph{target binding} is correct when it matches the trial's mapping. A validated command for skill $k_j$ retrieves its embedding:
\begin{equation}
 g_t=\begin{cases}
 g_{k_j},&\text{on an accepted skill update},\\
 g_{t-1},&\text{otherwise}.
 \end{cases}
 \label{eq:agent-goal-update}
\end{equation}
The projection maps this embedding to the student's latent input for inspection or presentation. One request may be pending while local control continues. A separate gate can also stop the trial based on binding status and estimated orientation error (Sec.~\ref{sec:setup}).

\subsection{Geometric Vision: Pose Under Hand Occlusion}
\label{sec:pose}
The motor policy needs the object pose at every control step, and inspection is when pose is hardest to see: fingers cross in front of the object and large parts of it leave the view. A network that sees only RGB must then infer metric depth from appearance. We instead fuse the image with measured depth. The inputs are the segmented RGB image and up to 1,024 measured surface points of the object, each paired with its pixel location. A ResNet-34 encodes the image, and the feature at each point's pixel is sampled from the resulting map. A per-point MLP encodes the point's 3D position relative to the centroid of the observed points. The two features are concatenated, processed point-wise and max-pooled into a single vector, from which the network regresses the 3D positions of the object center and the eight corners of its bounding box in the camera frame. A rigid fit of the known keypoint layout to these predictions gives position, orientation and a fitting error, which is also passed to the local controllers. Depth anchors the estimate in metric space, while color resolves which face is which. The network is trained in simulation on Gaussian-splat renderings~\cite{bhardwaj2026viserdex} with hand occlusion, depth noise and point dropout, and the same design is used for all simulated objects and on the physical hand.

\subsection{Local Control During and After Reasoning}
\label{sec:wait}
The agent chooses goals at irregular intervals, but the hand needs a command at every control step. We place local controllers between the adapted student and the joints. A sensor encoder and a goal encoder feed a fusion layer that predicts corrections to the student's commands. The sensor features are proprioception, measured pose, the student's recurrent state and proposal, the pose-fitting error, and the binding and request status.

\paragraph{Waiting and execution commands.}
When a request is issued, we record the current pose and command as the \emph{request anchor}. The waiting actor receives this anchor and the elapsed waiting time, and predicts a speed logit $r_t$ and joint correction values $v_t$. With normalized current joints $\bar q_t$ and clipped student targets $\bar u_t$, the command is
\begin{align}
 \alpha_t&=\sigmoid(4r_t+\logit(0.15)),\\
 b_t&=\begin{cases}
 \bar q_t+\alpha_t(\bar u_t-\bar q_t),&m_t=1,\\
 \bar u_t,&m_t=0,
 \end{cases}\\
 a_t&=\clip\bigl(b_t+0.35\tanh(v_t),-1,1\bigr).
\label{eq:control}
\end{align}
While waiting, the hand moves toward the student's proposal at a learned fraction $\alpha_t$ of full speed. Zero actor outputs recover fixed slowing with coefficient 0.15. Slowing only scales the student's motion. The joint correction $v_t$ can also change its direction. When no request is pending, a separate execution actor supplies $v_t$ and the proposal is followed at full speed.

\paragraph{Teacher-supervised correction.}
The frozen teacher provides the labels for both actors: actions that hold the request anchor during waiting, and actions toward the active goal during execution. Each actor is trained against these labels with a penalty on its correction $\delta_\phi=0.35\tanh(v_t)$:
\begin{equation}
 \mathcal{L}_{\mathrm{control}}=\mathbb{E}_{(s,g,a^*)\sim\mathcal{D}}\left[\|a_\phi(s,g)-a^*\|_2^2+0.01\|\delta_\phi(s,g)\|_2^2\right].
\label{eq:control_loss}
\end{equation}
Here $s$ collects the sensor features, $g$ is the active goal and $a^*$ is the teacher action. Before target binding, $g$ is a startup or inspection skill. The deployed actors see only measured inputs and the active goal, and the student is held fixed while they are fitted.

\paragraph{Closed loop.}
At each control step, we estimate the pose, run the recurrent student and the active controller, and send joint targets. The request anchor provides a holding reference while the next goal is undecided. Sensor feedback keeps the joint commands responsive throughout this waiting period. Because the hand keeps moving during inference, each new agent image shows where the object actually is by then. True pose is used only for training supervision and for scoring. Stopping and scoring are defined in Sec.~\ref{sec:setup}.

\section{Experiments}
\label{sec:experiments}
We organize the experiments around four questions.
\begin{list}{}{\setlength{\leftmargin}{1.8em}\setlength{\labelwidth}{1.4em}\setlength{\labelsep}{0.4em}\setlength{\itemsep}{3pt}\setlength{\parsep}{0pt}\setlength{\topsep}{4pt}\setlength{\partopsep}{0pt}}
\item[\textbf{Q1}:] how does the complete system compare with VLM baselines across objects, target mappings and languages?
\item[\textbf{Q2}:] how should the hand be controlled while the agent reasons?
\item[\textbf{Q3}:] does exploration matter, that is, does the agent need new views and does it help to let it choose them?
\item[\textbf{Q4}:] does the system transfer to a physical hand?
\end{list}

\subsection{Setup and Reporting}
\label{sec:setup}
\paragraph{Objects and marking.}
Simulation uses Revo3 assets in Isaac Lab 3.0/Newton. Q1 covers six objects: cube, dice, duck, hedgehog, ball and milk carton. Each has six marked surface regions with fixed presentation poses. The \emph{mapping} assigns each mark to a motor skill. Q1 changes which mark each skill presents while keeping the six physical reference orientations fixed.

\paragraph{Systems and models.}
\emph{Rule} and \emph{Fine-tuned} use local Qwen3-VL-4B-Instruct~\cite{qwen3vl}, with rule-based goal selection and learned goal-vector prediction, respectively. \emph{Fine-tuned + ctrl.} adds the local waiting and execution controllers. REVEAL uses a hosted vision-language agent, recorded as \texttt{gpt-6-astra}, for visual reasoning and validated tool calls. All systems share the object policy, RGB-D pose estimator, skill dictionary and stopping rule. All simulation and real-hand task experiments use RGB-D pose estimation for motor feedback; the agent receives RGB images. When the initial view is insufficient, the baseline variants follow a fixed inspection schedule, while REVEAL chooses inspections from new observations. Q1 compares complete systems; Q2 and Q3 isolate control and exploration components.

\paragraph{Timing and completion.}
A cube trial allows up to six agent calls within 120 seconds of simulated control at 30~Hz, and the other objects run at 20~Hz. Physics continues during model latency, and a reply takes effect only after inference has finished. For the cube, a stopping check runs at 3~Hz and ends the trial once a target is bound, no request or inspection is pending, and the measured orientation error is at most 0.16 radians. A trial is scored as a success if the binding is correct, the true full-quaternion error at the stop is at most 0.16 radians, and the object was not dropped. The other objects use the same criteria.

\paragraph{Trials and statistics.}
Unless stated otherwise, each simulated condition has 40 trials, 20 per evaluation seed, and compared methods share initial physical states and scored targets. Q2 uses three seeds, for 120 trials per method. The agent runs on a hosted service, so a small number of calls fail for reasons unrelated to the method, such as a timeout or a dropped connection. In Q1 and Q3 we call these \emph{service errors} and remove the matched trial from every method, reporting rates over the trials that remain. Paired comparisons use two-sided exact McNemar tests, unadjusted unless a Holm correction is stated.

\begin{figure*}[!t]
\centering
\includegraphics[width=\textwidth]{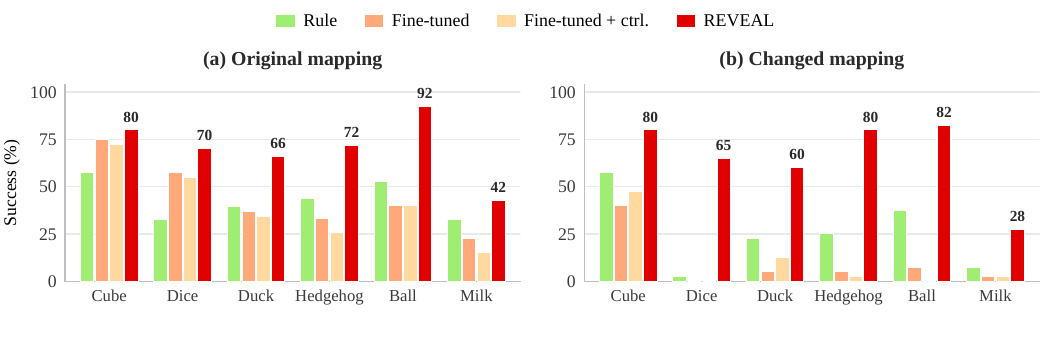}
\caption{\textbf{Q1: complete-system comparison on six objects.} Success rate per object for the four systems, under the original and the changed target-to-skill mapping.}
\label{fig:q1-four-way}
\end{figure*}

\subsection{Q1: Objects, Target Mappings and Language}
We compare REVEAL with two baselines, Rule and Fine-tuned, and also evaluate Fine-tuned with local controllers. We test six objects under original and changed target-to-skill mappings (Fig.~\ref{fig:q1-four-way}), then vary the language and wording of the instruction.

\paragraph{Six objects, two mappings.}
For each object and mapping, we scheduled 40 trials per system (Fig.~\ref{fig:q1-four-way}). The means weight the six objects equally. REVEAL leads on all six objects, averaging \QOneOriginalSuccess\% under the original mapping and \QOneChangedSuccess\% under the changed one. The strongest baseline changes from Fine-tuned (\QOneOriginalBaseline\%) to Rule (\QOneChangedBaseline\%). REVEAL's small decrease contrasts with the collapse of fine-tuned systems when their learned associations change; adding local controllers does not recover their performance. The milk carton remains the hardest object for REVEAL.

\paragraph{Reading the mark.}
A cube study changes only what the agent sees. Over 40 matched states we show the original letters, reassigned letters, or no letters, keeping the pose estimator's input and the lighting fixed. Reassigning the letters moves the correct answer away from where the fine-tuned system expects it, and that system loses about half of its successes while REVEAL does not move. Most of its remaining errors follow the old lettering. Rule, which never learned an association, is unaffected either way. Hiding the letters removes the answer entirely: REVEAL and Rule then succeed in none of their trials, and Fine-tuned in three, below the rate it would reach by guessing. On the die, rotating the visual mesh changes which pip count each skill presents. REVEAL still outperforms both baselines under this mapping (Fig.~\ref{fig:q1-four-way}).

\paragraph{Language and wording.}
We test standard and reworded English and Chinese instructions on three objects, keeping weights, mapping and tolerance fixed without retraining for Chinese.

\begingroup
\begin{table}[!htbp]
\centering\small
\setlength{\tabcolsep}{2pt}
\begin{tabular*}{\linewidth}{@{}l@{\extracolsep{\fill}}rrrr@{}}
\toprule
 & \multicolumn{2}{c}{English} & \multicolumn{2}{c}{Chinese}\\
System & Standard & Rewrite & Standard & Rewrite\\
\midrule
\textbf{Cube} ($n$) & 56 & 59 & 57 & 53\\
Rule VLM & 48.2 & 45.8 & 31.6 & 32.1\\
Fine-tuned VLM & 71.4 & 72.9 & 75.4 & \textbf{81.1}\\
REVEAL & \textbf{75.0} & \textbf{79.7} & \textbf{84.2} & 67.9\\
\midrule
\textbf{Duck} ($n$) & 60 & 59 & 60 & 60\\
Rule VLM & 50.0 & 25.4 & 33.3 & 31.7\\
Fine-tuned VLM & 38.3 & 30.5 & 31.7 & 35.0\\
REVEAL & \textbf{68.3} & \textbf{67.8} & \textbf{68.3} & \textbf{76.7}\\
\midrule
\textbf{Hedgehog} ($n$) & 60 & 60 & 52 & 60\\
Rule VLM & 46.7 & 38.3 & 36.5 & 36.7\\
Fine-tuned VLM & 38.3 & 31.7 & 34.6 & 25.0\\
REVEAL & \textbf{73.3} & \textbf{76.7} & \textbf{75.0} & \textbf{76.7}\\
\bottomrule
\end{tabular*}
\caption{\textbf{Q1: language and wording coverage.} Success (\%) over the $n$ common trials of 60 scheduled per condition. Bold marks the highest rate.}
\label{tab:language-objects}
\end{table}

\endgroup

On duck and hedgehog, REVEAL remains stable across conditions and exceeds Fine-tuned in every cell after Holm correction (Table~\ref{tab:language-objects}). On the cube, no comparison resolves their difference; Fine-tuned leads in one cell. No system shows a significant effect of language or wording, suggesting that object identity matters more in these trials.

\subsection{Q2: Control During Agent Reasoning}
\begin{figure}[!t]
\centering
\includegraphics[width=\columnwidth]{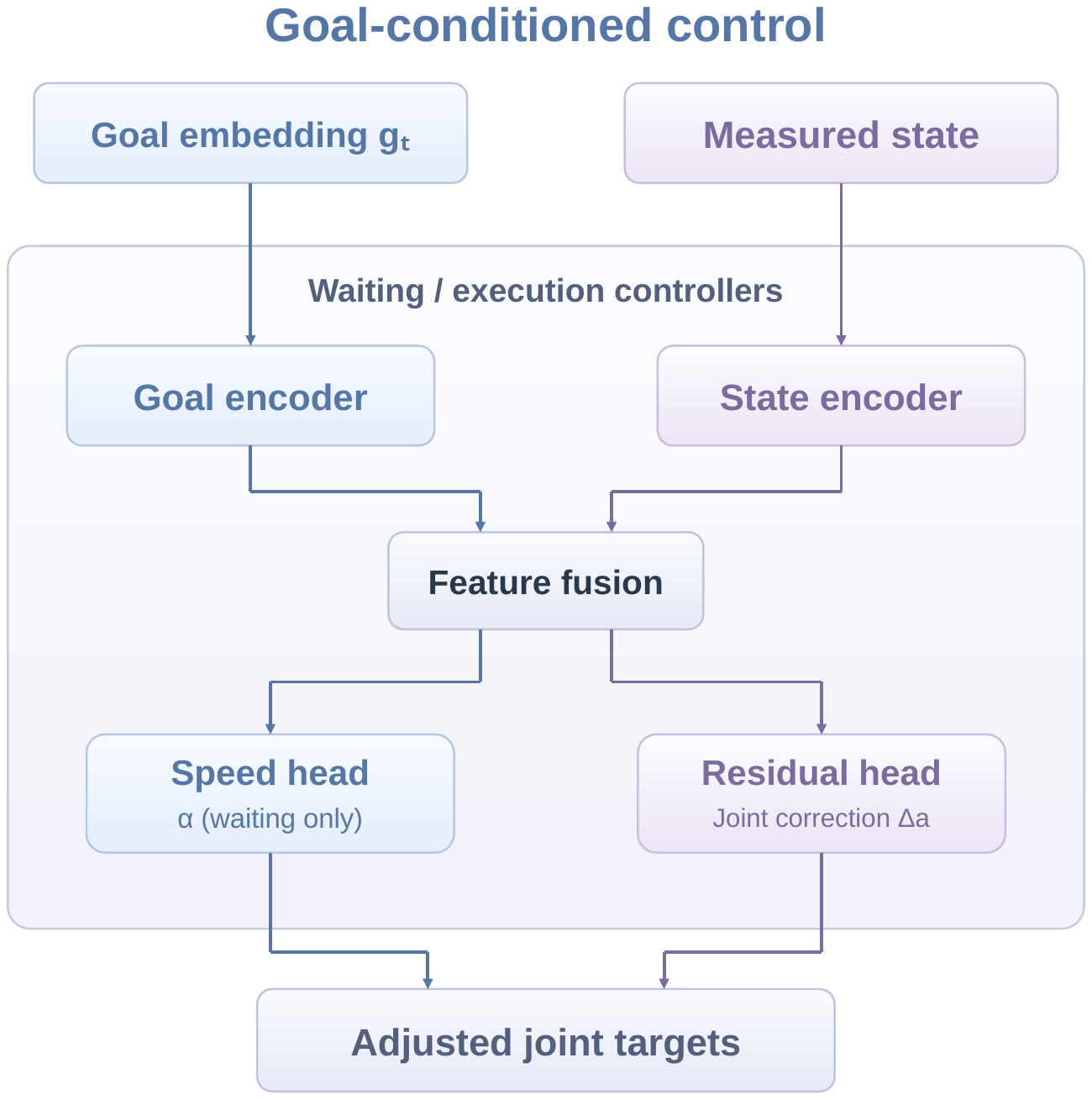}
\caption{\textbf{Goal-conditioned local control.} The goal embedding and the measured state are encoded separately, fused, and decoded into a waiting speed $\alpha$ and a joint correction $\Delta a$.}
\label{fig:controller-architecture}
\end{figure}

\begin{figure*}[!t]
\centering
\includegraphics[width=\textwidth]{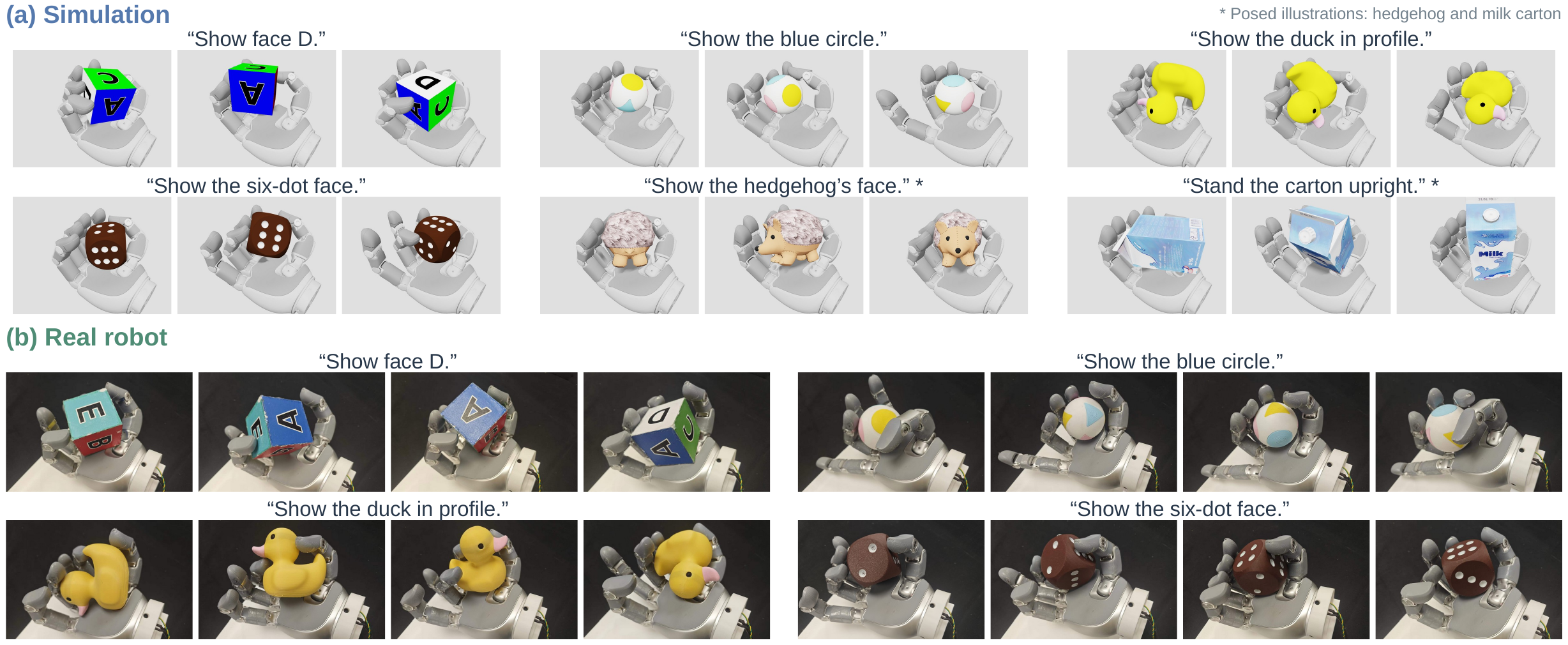}
\caption{\textbf{Evaluation objects.} (a) Six objects and example instructions in simulation; hedgehog and milk-carton poses are illustrations. (b) Real execution frames for four objects on the Revo3 hand.}
\label{fig:sim-real-overview}
\end{figure*}

Q1 compares complete systems, which differ in several components. The next two studies change one component at a time, starting with control. What should the hand do while the agent is thinking? Figure~\ref{fig:controller-architecture} shows the local controller. We compare four choices: keep following the student's command, slow it by a fixed coefficient, learn the slowing coefficient, or learn slowing together with a bounded joint correction. All four use the same execution controller once a reply has arrived, and the trained weights stay fixed.

Following the student at full speed performs worst, with half its failures occurring as waiting drops (Table~\ref{tab:waiting}). Fixed slowing roughly halves these drops and improves success by about a dozen points. Learned slowing further reduces waiting drops but increases execution failures, finishing below fixed slowing. Adding joint correction avoids this trade-off and leads across all outcome categories. The controller needs to adjust the direction of joint motion as well as its speed.

On the duck, with requested targets permuted, the full controller again leads. Fixed and learned slowing remain close, but continued execution now matches fixed slowing. We evaluated the duck separately from the cube.

\begin{table}[t]
\centering\small
\setlength{\tabcolsep}{2.5pt}
\begin{tabularx}{\linewidth}{@{}Xrrrrr@{}}
\toprule
Waiting policy & Success & \% & \shortstack{Wait\\drops} & \shortstack{Exec.\\drops} & Other\\
\midrule
Continue student & 73/120 & 60.8 & 24 & 14 & 9\\
Fixed slowing & 88/120 & 73.3 & 13 & 8 & 11\\
Learned slowing & 82/120 & 68.3 & 7 & 14 & 17\\
\textbf{Slowing + correction} & \textbf{104/120} & \textbf{86.7} & \textbf{5} & \textbf{4} & \textbf{7}\\
\bottomrule
\end{tabularx}
\caption{\textbf{Q2: controller ablation on the cube.} Outcome counts per method, 120 trials each. Wait and execution drops denote failure stages. Other holds the remaining failures.}
\label{tab:waiting}
\end{table}

\subsection{Q3: Visual Exploration and Feedback}
We now turn to the agent. Three interventions examine how it acquires and uses evidence (Table~\ref{tab:q3-feedback}): whether it receives feedback at all, whether that feedback contains new images, and whether it chooses its own inspection actions. Each comparison has its own set of 40 matched pairs, so the numbers within a block are comparable and the numbers between blocks are not.

\begin{table}[!htbp]
\centering\small
\begin{tabular}{lrrrr}
\toprule
Condition & Success & \% & Drops & Calls\\
\midrule
\multicolumn{5}{l}{\textbf{(a) Continued feedback: one vs. up to six calls}}\\
\AblationFeedbackRows
\midrule
\multicolumn{5}{l}{\textbf{(b) Fresh visual evidence: same six-call cap}}\\
\ImageRefreshRows
\midrule
\multicolumn{5}{l}{\textbf{(c) Inspection policy: cube}}\\
\InspectionPolicyRows
\midrule
\multicolumn{5}{l}{\textbf{(d) Inspection policy: ball}}\\
\PigInspectionPolicyRows
\bottomrule
\end{tabular}
\caption{\textbf{Q3: visual evidence and inspection choices.} Success, drops and model calls per comparison, 40 matched pairs each. Comparisons (a,b) use the cube.}
\label{tab:q3-feedback}
\label{tab:feedback}
\label{tab:image-refresh}
\end{table}

\paragraph{Continued feedback.}
A single call gives the agent one image and asks it to plan every subsequent action in advance. Continued feedback lets it call again, each time with a new image and the history of what it has already done. Controllers, stopping and time limits are identical. Feedback wins almost every pair, and it wins for a specific reason: the single-call agent usually recognizes that the target is not visible and declines to commit, and in most of those trials a second look is all that was needed. In the feedback arm, most first bindings come after an inspection rather than from the initial view.

\paragraph{Fresh images versus repeated calls.}
Repeated calls might help without providing new evidence. Both conditions therefore share the six-call cap, numeric feedback, executed history and local control; only the image changes: the current view or the first frame repeated. Repeating the first frame recovers little. Nearly all its successes bind correctly on the first call, with no additional correct bindings later. The gain depends on fresh visual evidence, not merely additional calls.

\paragraph{Agent-chosen inspections.}
We next vary who chooses the inspection. In the adaptive arm, the agent selects its direction and duration; the fixed arm follows a prescribed sweep over the six skills. Both retain the agent's decisions to inspect, bind or abstain and share the model, controllers, image input, history format and stopping rule.

On the ball, adaptive inspection wins most pairs and the difference is statistically resolved (Table~\ref{tab:q3-feedback}). Similar drop counts locate the gap in target discovery rather than retention. Adaptive inspection also uses fewer calls and tokens. The cube shows a similar direction and magnitude, but 40 pairs do not resolve the difference. The ball protocol was fixed before its trials.

\subsection{Q4: Pose Estimation and Sim-to-Real Transfer}
\paragraph{Pose estimation under hand occlusion.}
We compare with a ViserDex-style RGB-only baseline trained for the same object, camera and keypoints~\cite{bhardwaj2026viserdex} (Table~\ref{tab:pose-summary}). Across 6,144 simulated frames, adding measured depth raises recall by about seventy percent at the scoring tolerance and more than triples it at a tighter tolerance. It also avoids the baseline's unusable predictions on dozens of frames. Both estimators lose accuracy as the fingers cover more of the cube. RGB-D recall is high below one-quarter occlusion and falls sharply when more than half the cube is hidden. The test includes steep camera pitches that hide most of the object. On 1,000 real cube frames, a multi-view FoundationPose reference~\cite{wen2024foundationpose} confirms a larger improvement. Our estimator is shared by all simulated and physical experiments.

\begin{table}[!htbp]
\centering\small
\setlength{\tabcolsep}{4pt}
\begin{tabular}{lrrr}
\toprule
 & \multicolumn{2}{c}{Simulation} & Real\\
\cmidrule(lr){2-3}\cmidrule(lr){4-4}
Estimator & 10\,mm / 10$^\circ$ & 5\,mm / 5$^\circ$ & 10\,mm / 10$^\circ$\\
\midrule
ViserDex-style & 37.53 & 14.63 & 40.7\\
\textbf{Ours} & \textbf{64.73} & \textbf{47.56} & \textbf{87.3}\\
\bottomrule
\end{tabular}
\caption{\textbf{Q4: pose recall (\%) on the cube under hand occlusion.} Recall requires both errors below the listed thresholds.}
\label{tab:pose-summary}
\end{table}

\paragraph{Real-hand evaluation.}
We evaluate all four systems on a physical Revo3 hand with a RealSense D405 camera: four objects (cube, dice, ball and duck), 20 trials per object and method. Success requires stopping within $15^\circ$ of the requested presentation pose without a drop, which is the simulation criterion at a looser physical tolerance. REVEAL achieves 87.5\% success, about twenty points above the strongest baseline (Table~\ref{tab:hardware-results}), and leads on every object. Fine-tuning helps, while adding local controllers does not improve its results. Duck is the hardest for every system.

Fine-tuned + ctrl. is slightly below Fine-tuned and well below REVEAL. With 20 trials per cell, the small difference between the two fine-tuned systems is unresolved; the control addition does not explain the hardware margin. Q3 separately isolates inspection choice in simulation. Figure~\ref{fig:sim-real-overview} shows the objects and example instructions.

\begin{table}[!htbp]
\centering\footnotesize
\setlength{\tabcolsep}{2pt}
\begin{tabular}{lcccc}
\toprule
\multirow{2}{*}{Object} & \multirow{2}{*}{Rule} & \multirow{2}{*}{Fine-tuned} & Fine-tuned & \multirow{2}{*}{REVEAL}\\
 & & & + ctrl. & \\
\midrule
Cube & 9/20 (45\%) & 15/20 (75\%) & 14/20 (70\%) & \textbf{18/20 (90\%)}\\
Dice & 8/20 (40\%) & 14/20 (70\%) & 14/20 (70\%) & \textbf{18/20 (90\%)}\\
Ball & 9/20 (45\%) & 13/20 (65\%) & 12/20 (60\%) & \textbf{19/20 (95\%)}\\
Duck & 6/20 (30\%) & 11/20 (55\%) & 10/20 (50\%) & \textbf{15/20 (75\%)}\\
\midrule
Total & 32/80 (40\%) & 53/80 (66.25\%) & 50/80 (62.5\%) & \textbf{70/80 (87.5\%)}\\
\bottomrule
\end{tabular}
\caption{\textbf{Q4: real-hand task completion.} Successes/trials, 20 per object and method.}
\label{tab:hardware-results}
\end{table}

\section{Discussion}

A language target has to be made visible before it can be made a goal, and in a hand, the act of making it visible is the act that puts the grasp at risk. REVEAL answers this by separating the rate at which the object is understood from the rate at which it is held, and the controlled studies show that the two rates form one design rather than two interchangeable modules. A system that learned the mapping collapses when the mapping moves, while one that explores keeps finding the target.

\paragraph{Limitations.}
Tactile feedback could help reduce drops. The pose estimator is the weakest link under heavy occlusion, where both it and the policy degrade past roughly half the object hidden, and the mark itself must be legible, so transparent, reflective and deformable objects remain untested. The agent is a hosted model that answers in seconds, which the local controllers absorb, but a stronger model able to act inside the control loop would remove the wait altogether.

\section*{LLM Usage Statement}
OpenAI Codex assisted with manuscript polishing, literature searches for related work, code and implementation, and analysis of experimental data.
{\small\bibliographystyle{ieeenat_fullname}\bibliography{references}}
\end{document}